\pdfoutput=1
\documentclass[letterpaper]{article}
\usepackage{aaai2027}
\nocopyright
\usepackage[hyphens]{url}
\usepackage{graphicx}
\usepackage{natbib}
\usepackage{caption}
\usepackage{mathtools}
\usepackage{booktabs}
\usepackage{amsmath}
\usepackage{amssymb}
\usepackage{multirow}
\title{Conditional Generative Alignment for Non-Aligned RGB-T Tracking}

\author{
Binxin Luo\textsuperscript{\rm 1,\rm 2,\rm 3},
Haorui Zuo\textsuperscript{\rm 1,\rm 2},
Meihui Li\textsuperscript{\rm 1,\rm 2},
Naveed Akhtar\textsuperscript{\rm 3}
}

\affiliations{
\textsuperscript{\rm 1}State Key Laboratory of Optical Field Manipulation
Science and Technology, Institute of Optics and Electronics,\\
Chinese Academy of Sciences\\
\textsuperscript{\rm 2}University of Chinese Academy of Sciences\\
\textsuperscript{\rm 3}The University of Melbourne\\
luobinxin23@mails.ucas.ac.cn,
zuohaorui@sina.com,
limeihui@ioe.ac.cn,\\
naveed.akhtar1@unimelb.edu.au
}

\begin{document}

\maketitle

\begin{abstract}
Leveraging complementary visible (RGB) and thermal infrared (TIR) signals, RGB-T tracking promises robust results.
However, it must rely on precise spatial correspondence between the two modalities.
In practice, sensor displacement and platform motion often lead to poor correspondence, thereby neutralizing RGB-T tracking benefits. To address that, existing approaches either estimate explicit geometric transformations, which become unreliable under complex misalignment, or rely on tracker-specific implicit fusion strategies, which lack generalization.
We address this bottleneck by developing a first-of-its-kind method that reformulates cross-modal alignment as a conditional feature generation problem,  and introduce Conditional Generative Alignment (CGA). Conditioned on RGB and TIR inputs, CGA reconstructs an RGB-referenced pseudo-TIR representation from a Gaussian latent, enabling flexible thermal feature reorganization under large or locally varying misalignment. To improve conditional generation, CGA introduces two key components: (i) Template-relative Correspondence Prior, which exploits search-template interactions to guide feature reorganization, and (ii) Structural Feedback Alignment, which employs Mamba-based discrepancy modeling to correct residual structural inconsistencies. A lightweight adapter enables CGA to integrate seamlessly with various RGB-T trackers without modifying their fusion or prediction modules.
We establish the efficacy of our approach with an extensive evaluation, improving the precision rate by 6.1\% on a strong baseline on challenging datasets while maintaining practical online tracking speeds.
\end{abstract}

\section{Introduction}
Visual object tracking is a fundamental computer vision task with applications in video surveillance, autonomous driving, and unmanned aerial systems \cite{visualtrack_survey}. RGB-T tracking exploits  thermal infrared (TIR) modality to complement RGB cues, since thermal radiation information is less sensitive to illumination changes \cite{lasher,tbsi}. Existing RGB-T trackers are nevertheless developed largely under an implicit assumption that the two modalities are spatially aligned, so features at corresponding coordinates can be directly compared and fused \cite{vipt}. However, in practice, sensor displacement, imperfect calibration, and platform motion can invalidate this assumption \cite{nat,sfcatrack,amnet}.

\begin{figure}[t]
\centering
\includegraphics[width=0.92\columnwidth]{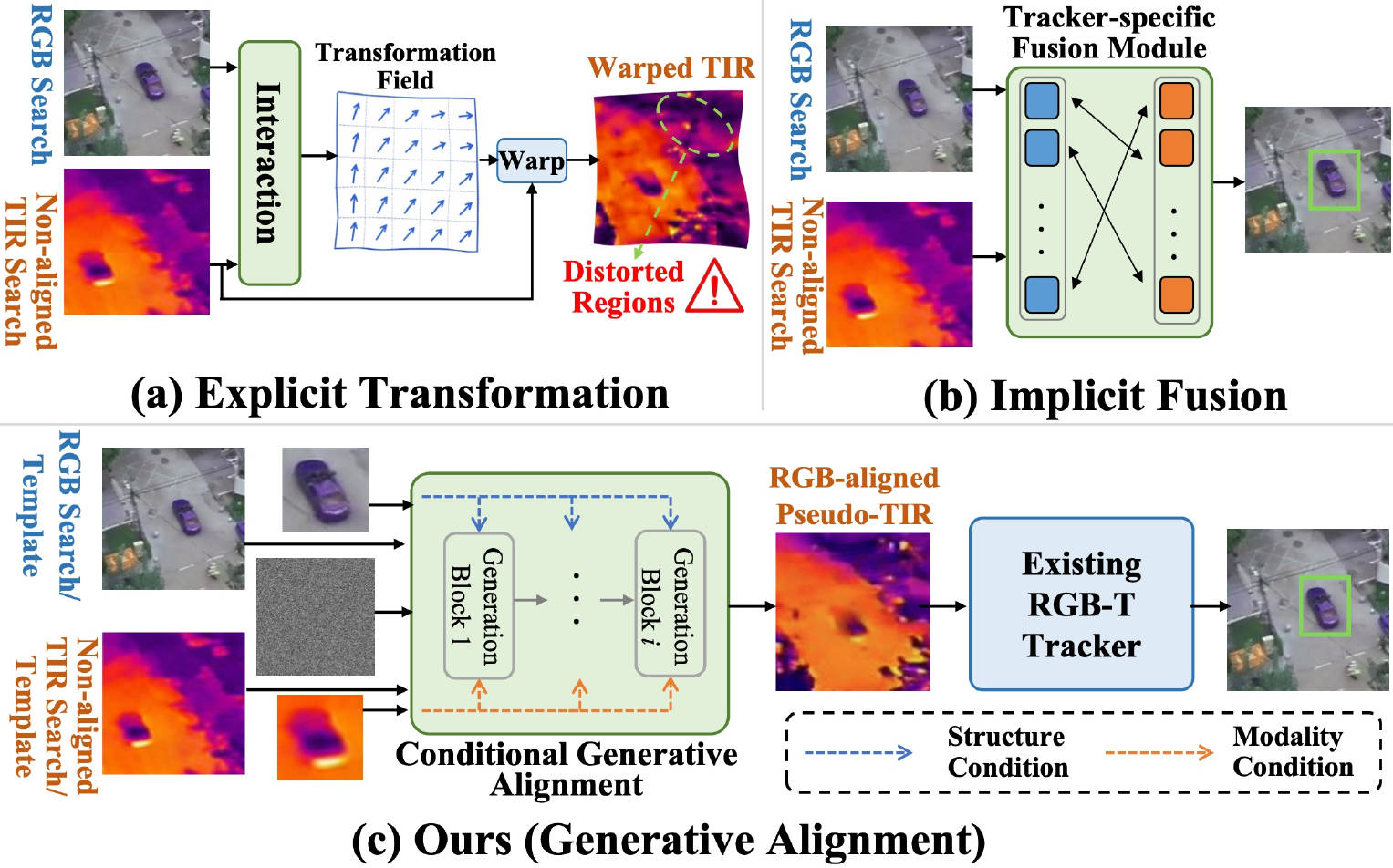}
\caption{Key difference between the proposed and existing paradigms for non-aligned RGB-T tracking. (a) Explicit transformation is vulnerable to distortions.
(b) Implicit fusion can only handle misalignment with tracker-specific  interactions. (c) We generate an RGB-aligned pseudo-TIR representation to address complex spatial discrepancies and provide a generic front-end for diverse RGB-T trackers.}
\label{fig1}
\end{figure}

Spatial non-alignment directly undermines coordinate-dependent multimodal interaction. Common operations such as concatenation, summation, and gating may associate RGB and TIR features from different scene regions, producing ambiguous representations for target localization.
Existing non-aligned RGB-T tracking methods can be broadly grouped into two paradigms: \textit{Explicit Transformation} and \textit{Implicit Fusion}.
The former estimate a homography, offset field, or another spatial mapping to warp one modality toward the other \cite{nat,sfcatrack} -  Fig.~\ref{fig1}~(a).
This strategy can be effective for simple or regular geometric discrepancies, such as translation and scale variation. However, when the discrepancy is local or irregular, establishing a reliable dense mapping becomes highly challenging,
leading to distorted warping and poor tracking performance.
Implicit fusion methods instead incorporate alignment-aware interaction into multimodal representation learning \cite{crsot,aligntrack} - Fig.~\ref{fig1}(b).
Their alignment mechanisms are  inadvertently coupled with specific backbones, fusion locations, or prediction pipelines. Transferring them to   different trackers  requires tracker-specific adaptation.

These limitations call for a different treatment of cross-modal alignment in RGB-T tracking.
Hence, for the first time, we take a generative perspective - Fig.~\ref{fig1}(c).
We generate an aligned pseudo-TIR feature representation that follows the spatial layout of the RGB search region while preserving corresponding thermal cues from the non-aligned TIR input. This formulation does not require an explicit geometric transformation between modalities, making it more suitable for complex non-aligned scenarios. Moreover, by decoupling the alignment process from specific fusion designs, the generated representation can be connected to existing RGB-T trackers through simple interface adaptation. Based on this idea, we propose  a tracker-agnostic Conditional Generative Alignment (CGA) approach  for non-aligned RGB-T tracking.

Starting from a Gaussian latent, CGA performs a single forward generation pass through a stack of Modality-Guided Generation Blocks. Each block injects RGB structure into the evolving latent and accesses the non-aligned TIR modality feature through prior-guided cross-attention.
To obtain more reliable spatial correspondences during cross-modal information transfer, we introduce Template-relative Correspondence Prior (TCP). Since the RGB and TIR search regions contain the same target, they can be related by interacting each modality with the template. Based on this observation, TCP derives template-relative contextual descriptors from the interacted search features, which encode implicit correspondence priors between modalities for reorganizing relevant thermal cues from the non-aligned TIR condition.
To correct residual deviations during generation, Structural Feedback Alignment (SFA) models global and local discrepancies against the RGB reference via Mamba-based \cite{mamba,vmamba} joint spatial and interleaved pairwise scanning for residual refinement.

A lightweight interface adapter aligns the generated feature to the interface of diverse downstream RGB-T trackers. Extensive experiments on multiple non-aligned RGB-T tracking benchmarks demonstrate that existing RGB-T trackers equipped with CGA achieve state-of-the-art performance, while plug-in evaluations with multiple representative trackers show consistent improvements.
Our analysis shows that CGA introduces moderate runtime overhead while maintaining practical online tracking speeds.
The key contributions of our work are  as follows:
\begin{itemize}
 \item We formulate non-aligned RGB-T tracking as a generative alignment problem for the first time, and propose CGA. By generating an aligned pseudo-TIR representation, our approach flexibly handles more complex spatial discrepancies and serves as a general front-end for existing RGB-T trackers.
 \item Our method introduces a Template-relative Correspondence Prior (TCP), which constructs template-relative spatial context representations for the non-aligned search features, guiding the reorganization of thermal features.
 \item We develop Structural Feedback Alignment (SFA) for in-generation structural correction. By modeling global trends and fine-grained local deviations between RGB and evolving generation features, SFA improves the structural consistency of the generated features.
\end{itemize}

\section{Related Work}

\subsection{RGB-T Tracking}

RGB-T tracking combines visible (RGB) and thermal infrared (TIR) observations to exploit complementary cues under challenging conditions. Many early RGB-T trackers adopt MDNet-style frameworks with parallel branches, using diverse interaction mechanisms to adaptively weight and fuse modality features \cite{mdnet,cat,fanet,cmpp}. With the increasing adoption of attention mechanisms \cite{vaswani2017attention, dosovitskiy2021image}, more architectures employ it to model relations between templates and search regions, together with interactions across modalities \cite{tbsi, caformer}. Multimodal spatio-temporal modeling further facilitates cross-frame information aggregation, strengthening temporal representations and tracking robustness \cite{tatrack,mambavt,stmt}. However, most trackers assume spatially aligned inputs, leaving cross-modal interaction vulnerable to spatial displacements.
\subsection{Non-Aligned Multimodal Tracking}

Research on non-aligned multimodal tracking broadly follows two strategies: explicit transformation and implicit fusion. The former estimates spatial transformations to warp one modality toward the other. NAT exploits temporal continuity to iteratively estimate homographies, and SFCATrack employs a mixture of experts to adaptively predict offsets at different displacement scales \cite{nat,sfcatrack}. However, explicit mappings struggle with complex deformations.
By contrast, implicit fusion methods address misalignment within multimodal representation learning.
CRSOT employs modality uncertainty perception  to aggregate unaligned frames, while AlignTrack adopts a top-down paradigm that generates cross-modal priors to guide feature alignment \cite{crsot,aligntrack}.
Since such mechanisms are integrated with their respective feature extraction and fusion pipelines, adapting them to different trackers may require architecture-specific redesign. Our work formulates cross-modal non-alignment as a generative alignment problem. This design accommodates complex spatial discrepancies while remaining independent of specific architectures.

\begin{figure*}[t]
\centering
\includegraphics[width=0.88\linewidth]{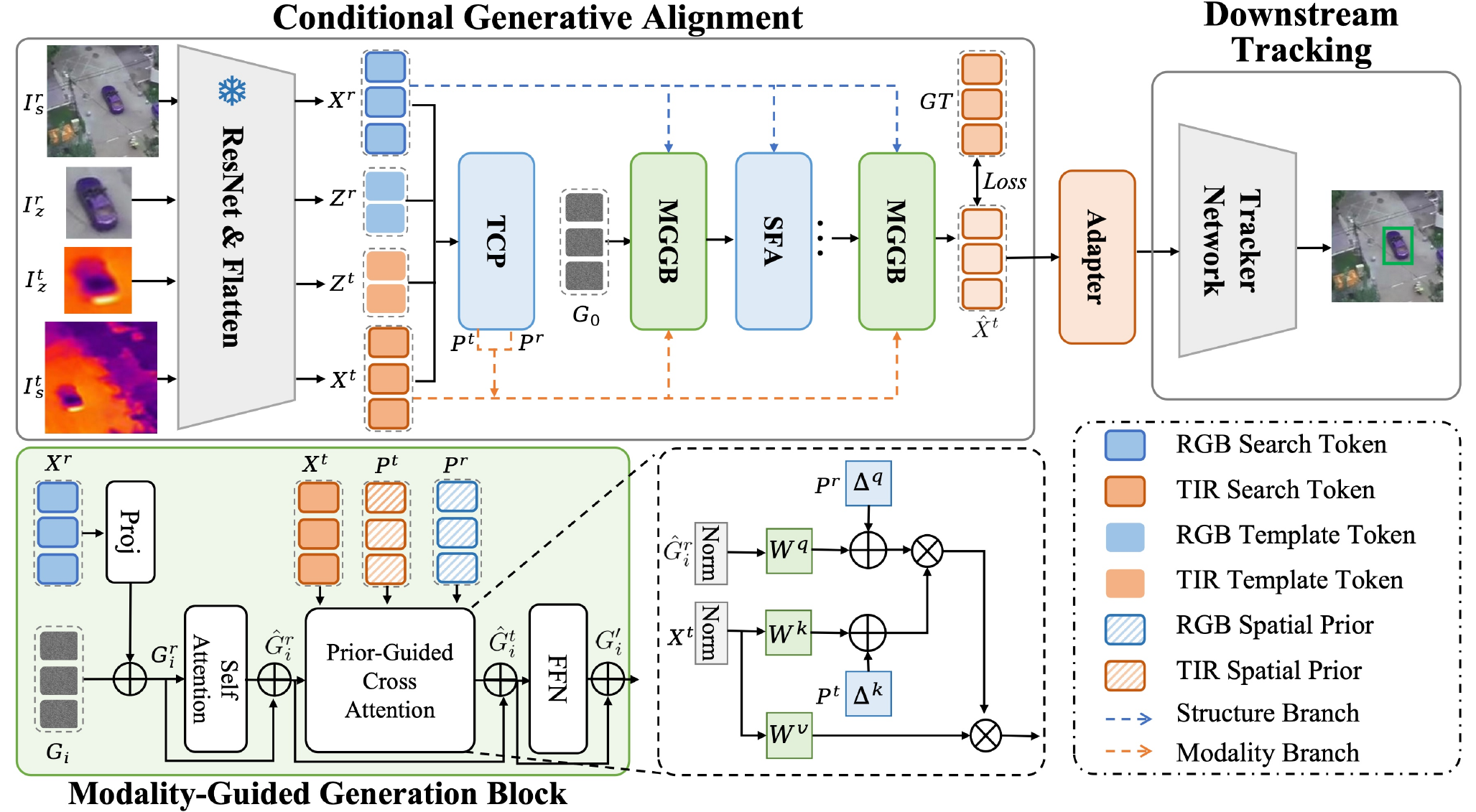}
\caption{Overview of the proposed Conditional Generative Alignment (CGA) framework. A frozen encoder maps the RGB and non-aligned TIR search regions and their templates into token sequences. CGA reconstructs an aligned pseudo-TIR feature from Gaussian latent through Modality-Guided Generation Blocks (MGGBs), where Template-relative Correspondence Prior (TCP) supplies spatial priors for cross-modal information transfer and Structural Feedback Alignment (SFA) corrects residual spatial deviations. The generated feature is adapted to the interface of a downstream RGB-T tracker.}
\label{fig:method}
\end{figure*}

\subsection{Generative Models for Visual Tracking}

Generative learning has been explored in tracking for multimodal fusion, temporal prediction, and modality reconstruction.  DiffusionTrack casts object tracking as a Noise-to-Target process over point sets, refining random hypotheses into the target state \cite{diffusiontrack}. GMMT combines multimodal features with random noise under conditional GAN or diffusion formulations to construct harder representations for feature fusion \cite{gmmt, ho2020denoising}. DreamTrack formulates temporal learning as a History-to-Future process and predicts multiple possible future target trajectories \cite{dreamtrack}. For modality-missing RGB-T tracking, SCDT performs conditional denoising to reconstruct missing information and enhance weak modalities \cite{scdt}.
Different from these methods, we investigate generative learning for cross-modal spatial alignment, reconstructing a spatially displaced TIR observation into an aligned representation for downstream tracking.

\section{Methodology}

\subsection{Overview}

Figure~\ref{fig:method} illustrates the overall pipeline of the proposed Conditional Generative Alignment (CGA) framework and its integration with a downstream RGB-T tracker. At inference, RGB and non-aligned TIR search regions share the same crop center without pre-registration or offset priors; aligned TIR targets are used solely as training supervision and are not required at test time. Given the search regions and modality templates, a frozen encoder maps all inputs into a stable feature space, and CGA reconstructs an RGB-aligned pseudo-TIR representation in a single forward pass through stacked Modality-Guided Generation Blocks (MGGBs). During generation, Template-relative Correspondence Prior (TCP) derives spatial priors that guide cross-modal transfer within the MGGBs, while Structural Feedback Alignment (SFA) is inserted between selected blocks to correct residual spatial deviations. A lightweight interface adapter then converts the generated feature to replace only the downstream tracker's TIR search feature without altering its core fusion or prediction architecture.

\subsection{Conditional Generative Alignment}

Given the RGB and TIR search regions \(I_s^r, I_s^t\) and their modality templates \(I_z^r, I_z^t\), CGA starts from a standard Gaussian latent \(G_0 \sim \mathcal{N}(0,I)\) and reconstructs an aligned pseudo-TIR representation:
\begin{equation}
\hat{X}^t = \mathrm{CGA}(G_0, I_s^r, I_s^t, I_z^r, I_z^t),
\end{equation}
which jointly maintains an RGB-consistent spatial structure while incorporating relevant thermal cues from the non-aligned TIR input.

To establish a stable feature-level space, we encode all inputs using a frozen ResNet backbone and flatten them into token sequences. The search features are denoted as \(X^r,X^t\in\mathbb{R}^{N_s\times C}\), while the template features are denoted as \(Z^r,Z^t\in\mathbb{R}^{N_z\times C}\).
Based on these, the generation process is performed by a sequence of Modality-Guided Generation Blocks (MGGBs).

Let \(G_i\) denote the input to the \(i\)-th MGGB. The RGB search feature is first projected and added to the evolving latent:
\begin{equation}
G_i^r = G_i + \operatorname{Ada}_i(X^r),
\end{equation}
where \(\operatorname{Ada}_i\) denotes the RGB adapter that encodes structural information from \(X^r\) for latent conditioning. This injection guides the evolving feature toward an RGB-consistent spatial structure.
Multi-head self-attention then captures long-range dependencies within \(G_i^r\) and refines its global structural representation, producing \(\hat{G}_i^r\).

Subsequently, Prior-Guided Cross-Attention (PGCA) is employed to introduce relevant thermal cues from the TIR condition \(X^t\) into \(\hat{G}_i^r\). Specifically, the template-relative priors \(P^r,P^t\) derived by TCP are injected into the query and key branches, respectively:
\begin{align}
P^r, P^t &= \mathrm{TCP}(X^r, X^t, Z^r, Z^t),\\
\hat{G}_i^t &= \hat{G}_i^r + \mathrm{CA}(Q_i^g, K_i^t, V_i^t),
\end{align}
\begin{equation}
\text{where }
\begin{cases}
Q_i^g = \hat{G}_i^r W_i^q + \Delta_i^q(P^r), \\
K_i^t = X^t W_i^k + \Delta_i^k(P^t), \\
V_i^t = X^t W_i^v,
\end{cases}
\end{equation}
where \(W_i^q\), \(W_i^k\), and \(W_i^v\) are learnable projection matrices, while \(\Delta_i^q(\cdot)\) and \(\Delta_i^k(\cdot)\) project the shared priors into the attention space of the \(i\)-th block. By incorporating the spatial priors into the query and key, PGCA enables cross-attention to leverage more reliable spatial correspondences, reorganizing thermal information from the non-aligned TIR feature into an RGB-consistent spatial layout.
Finally, the block output \(G_{i}'\) is obtained through a feed-forward network with residual connection.

Furthermore, to maintain structural consistency during generation, Structural Feedback Alignment (SFA) is inserted between selected blocks for intermediate structural correction:
\begin{equation}
\Delta G_{i} = \mathrm{SFA}(G_{i}', X^r), \quad G_{i+1} = G_i' + \Delta G_i.
\end{equation}
Unlike approaches that explicitly estimate a geometric deformation field, this generative formulation naturally accommodates diverse spatial discrepancies without being constrained to a specific misalignment pattern.

\begin{figure}[t]
\centering
\includegraphics[width=0.86\columnwidth]{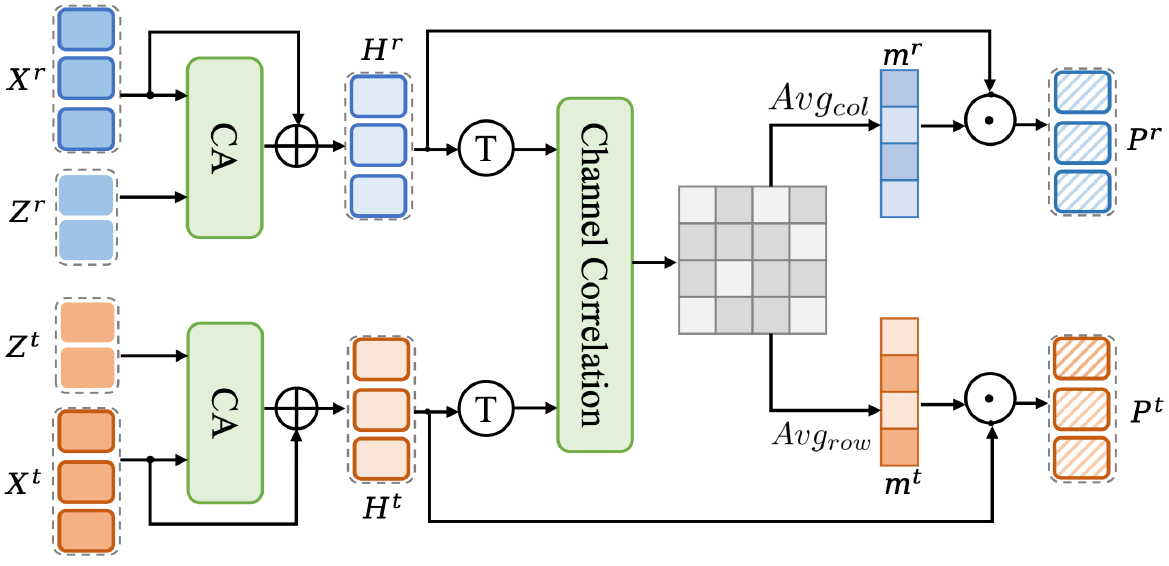}
\caption{Architecture of the Template-relative Correspondence Prior (TCP).}
\label{fig:tcp}
\end{figure}

\begin{figure}[t]
\centering
\includegraphics[width=0.86\columnwidth]{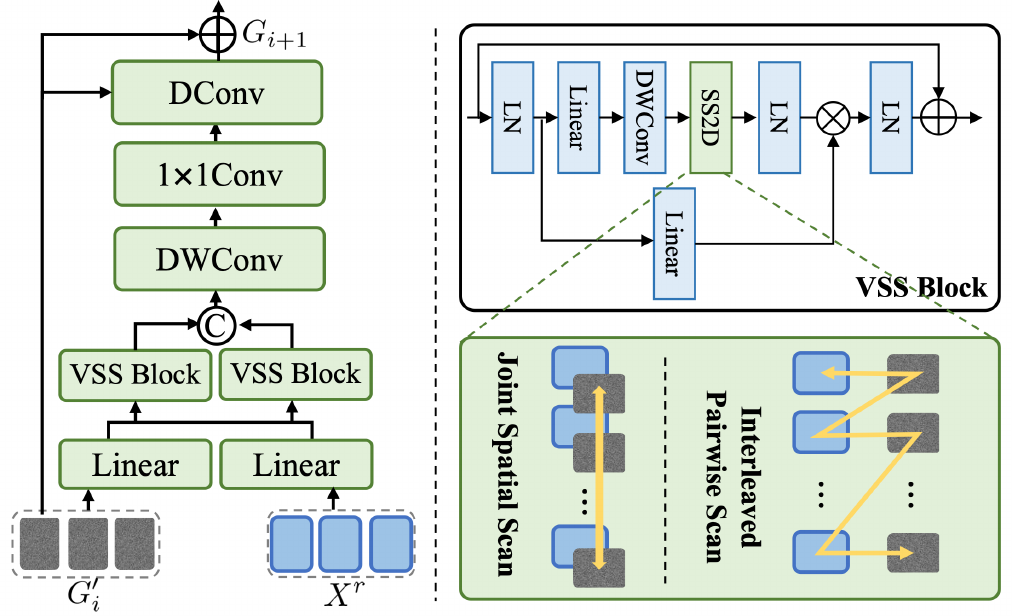}
\caption{Architecture of Structural Feedback Alignment (SFA). Right panel details the VSS block and scanning forms.}
\label{fig:sfa}
\end{figure}

\subsection{Template-relative Correspondence Prior}

To obtain more reliable spatial correspondences for cross-attention, TCP (Fig.~\ref{fig:tcp}) first performs cross-attention between each search feature and its modality-specific template:
\begin{gather}
H^m = X^m + \mathrm{CA}(X^m,Z^m,Z^m),\; m \in \{r, t\},\\
\mathrm{CA}(Q,K,V) = \mathrm{Softmax}\!\left(\tfrac{(Q W_Q)(K W_K)^\top}{\sqrt{d}}\right) V W_V,
\end{gather}
where $W_Q, W_K, W_V$ are learnable projection matrices, $d$ is the attention head dimension, and search features query the template keys and values. Through this interaction, each search token is characterized by its relation to the template rather than solely by its modality-specific appearance.

However, discrepancies in their channel distributions across modalities limit their direct use as comparable relational descriptors. We therefore further introduce cross-modal channel consistency enhancement.
After transposition, let
$\bar H^r=(H^r)^\top$ and $\bar H^t=(H^t)^\top$.
The cross-modal channel relation logits are computed as
\begin{equation}
S_c = \frac{(\bar H^r W_c^q)(\bar H^t W_c^k)^\top}{\sqrt{d_c}},
\end{equation}
where $S_c\in\mathbb{R}^{C\times C}$.
We then normalize $S_c$ along the RGB and TIR channel dimensions separately and aggregate the resulting relation maps:
\begin{align}
A_c^r&=\mathrm{Softmax}_{r}(S_c),
\quad
A_c^t=\mathrm{Softmax}_{t}(S_c),\\
m^r &=
\sigma\left(\mathrm{Avg}_{\mathrm{col}}(A_c^r)\right),
\quad
m^t =
\sigma\left(\mathrm{Avg}_{\mathrm{row}}(A_c^t)\right),
\end{align}
where $\sigma(\cdot)$ denotes the sigmoid function. Each element of
$m^r$ or $m^t$ represents the correlation of the corresponding channel
with channels from the other modality.
Finally, the vectors \(m^r\) and \(m^t\) are applied to their corresponding template-relative representations to obtain the spatial priors:
\begin{equation}
P^r = H^r \odot m^r, \quad
P^t = H^t \odot m^t.
\end{equation}
This calibration emphasizes channel responses with stronger cross-modal consistency.
The resulting priors \(P^r\) and \(P^t\) are injected into each cross-attention layer, providing a stable relational reference throughout the generation stages.

\subsection{Structural Feedback Alignment}

To correct residual structural discrepancies in the intermediate generation representation, we introduce Structural Feedback Alignment (SFA) for spatial refinement.

As illustrated in Fig.~\ref{fig:sfa}, SFA employs two Mamba-based scanning forms to characterize the discrepancy between the output feature \(G_{i}'\) of the \(i\)-th MGGB and the RGB feature \(X^r\) from global and fine-grained perspectives.

\noindent\textbf{Joint Spatial Scanning.}
To capture large-range structural deviations, the output feature and RGB reference are concatenated along the channel dimension:
\begin{align}
D_i^g &=\operatorname{Concat}_c(Linear(G_{i}'),Linear(X^r)),\\
U_i^g &=\mathcal{M}_g(D_i^g),
\end{align}
where \(D_i^g\in\mathbb{R}^{N_s\times 2C}\) and \(\mathcal{M}_g(\cdot)\) denotes bidirectional Mamba scanning \cite{zhu2024visionmamba} over the spatial sequence. By jointly encoding the generation and RGB representations at each spatial position and propagating their coupled cues over the full sequence, Mamba enables \(U_i^g\) to capture the global distribution of structural discrepancies between the two representations.

\noindent\textbf{Interleaved Pairwise Scanning.}
To explicitly model token-wise discrepancies between the generation feature and the RGB reference, we arrange their tokens in an interleaved sequence to obtain \(D_i^f\), where \(D_i^f\in\mathbb{R}^{2N_s\times C}\).
The interleaved sequence is processed by a second Mamba operator, after which the outputs are regrouped and concatenated along the channel dimension:
\begin{equation}
U_i^f =\operatorname{Reshape}(\mathcal{M}_f(D_i^f)).
\end{equation}
The interleaved arrangement enables direct token-wise comparison during sequence modeling, which allows \(U_i^f\) to emphasize fine-grained structural variations between the two representations.

The two scanning outputs are concatenated and fused via depth-wise and \(1\times1\) convolutions to predict deformable offsets \(O_i\), which guide deformable convolution \cite{dai2017dcn} to adaptively correct structural deviations:
\begin{align}
O_i &= \operatorname{Conv}_{1\times1}(\operatorname{DWConv}([U_i^g,U_i^f])),\\
\Delta G_i &= \operatorname{DeformConv}(G_i',O_i).
\end{align}
Combining both scanning forms enables SFA to capture richer structural discrepancies and preserve spatial consistency with the RGB reference throughout generation.

\subsection{Tracker Integration and Optimization}

\noindent\textbf{Tracker Integration.}
Since the generated pseudo-TIR representation \(\hat X^t\) may differ from a downstream RGB-T tracker's native feature interface in spatial scale, channel dimension, or distribution, we introduce a lightweight tracker-specific adapter \(\mathcal{A}\) to obtain the adapted feature \(X^t_a = \mathcal{A}(\hat{X}^t)\). It performs only the necessary interface transformations and replaces the original TIR search representation while retaining the tracker's original fusion and prediction pipeline.

\noindent\textbf{Two-stage Optimization.}
We adopt a two-stage training strategy to separately learn generative alignment and downstream tracking. In the first stage, CGA is trained independently to reconstruct an aligned pseudo-TIR representation. Specifically, the aligned TIR search region is encoded to construct the reconstruction target \(X_{\mathrm{gt}}^t\), and the generated representation \(\hat{X}^t\) is supervised using the generative alignment objective:
\begin{equation}
\mathcal{L}_{\mathrm{gen}}=
\operatorname{MSE}(\hat{X}^t,
X_{\mathrm{gt}}^t).
\end{equation}
In the second stage, the pretrained CGA is frozen. The interface adapter and the downstream RGB-T tracker are then jointly optimized using the original tracking objective:
\begin{equation}
\mathcal{L}_{\mathrm{tracker}}=
\lambda_{\mathrm{cls}}\mathcal{L}_{\mathrm{cls}}+
\lambda_{\mathrm{iou}}\mathcal{L}_{\mathrm{iou}}+
\lambda_{\ell_1}\mathcal{L}_{\ell_1},
\end{equation}
where \(\mathcal{L}_{\mathrm{cls}}\) denotes the target classification loss, while \(\mathcal{L}_{\mathrm{iou}}\) and \(\mathcal{L}_{\ell_1}\) supervise bounding-box regression. The exact loss terms and their weighting coefficients follow the original configuration of each downstream tracker.

\begin{table*}[t]
\centering
\begin{tabular}{@{}lcccccccccc@{}}
\toprule
\multicolumn{1}{@{}l}{\multirow[c]{2}{*}{Method}}
&
\multicolumn{1}{c}{\multirow[c]{2}{*}{Pub. Info.}}
& \multicolumn{3}{c}{LasHeR-Unaligned}
& \multicolumn{3}{c}{LUART}
& \multicolumn{3}{c}{MUART244} \\
\cmidrule(lr){3-5}
\cmidrule(lr){6-8}
\cmidrule(lr){9-11}
&
& PR$\uparrow$ & NPR$\uparrow$ & SR$\uparrow$
& PR$\uparrow$ & NPR$\uparrow$ & SR$\uparrow$
& PR$\uparrow$ & NPR$\uparrow$ & SR$\uparrow$ \\
\midrule

\multicolumn{11}{@{}l@{}}{\emph{General Trackers}} \\

  OSTrack~\cite{ostrack}
& ECCV 2022
& 58.8 & 53.1 & 45.9
& 46.8 & 41.9 & 34.2
& 47.5 & 42.3 & 34.7 \\

  ViPT~\cite{vipt}
  & CVPR 2023
  & 56.5 & 52.3 & 44.7
  & 54.4 & 49.6 & 41.8
  & 53.8 & 48.0 & 39.3 \\

  TBSI~\cite{tbsi}
  & CVPR 2023
  & 61.8 & 56.1 & 48.5
   & 57.2 & \underline{52.2} & \underline{45.1}
  & 56.0 & 49.3 & 40.1\\

  SDSTrack~\cite{sdstrack}
  & CVPR 2024
  & 59.3 & 53.9 & 46.5
    & 51.9 & 48.3 & 40.7
  & 50.1 & 43.4 & 35.6 \\

  GMMT~\cite{gmmt}
  & AAAI 2024
  & 59.4 & 54.5 & 46.8
    & 55.7 & 50.9 & 44.1
  & 56.5 & 49.2 & 41.4 \\

  BAT~\cite{cao2024bat}
  & AAAI 2024
  & 60.2 & 54.7 & 47.2
  & 55.8 & 51.2 & 44.0
  & 50.7 & 42.9 & 35.8\\

  SUTrack~\cite{suformer}
  & AAAI 2025
  & 57.1 & 52.7 & 43.9
    & 53.2 & 49.1 & 41.8
  & 51.5 & 43.9 & 36.1\\

  CAFormer~\cite{caformer}
  & AAAI 2025
  & 60.9 & 55.4 & 47.6
    & 54.3 & 49.7 & 42.1
  & 51.6 & 44.1 & 35.4\\

  AINet~\cite{lu2025ainet}
  & AAAI 2025
  & 62.7 & 56.9 & 49.4
    & 56.7 & 51.7 & 44.8
  & 57.4 & 50.6 & 40.6\\

  \midrule

\multicolumn{11}{@{}l@{}}{\emph{Trackers for Unaligned Inputs}} \\

  NAT~\cite{nat}
  & CISE 2024
  & 58.1 & 52.3 & 44.8
  & - & - & -
  & - & - & - \\

  SFCATrack~\cite{sfcatrack}
  & AAAI 2026
  & 60.7 & 55.1 & 47.9
    & \underline{57.3} & 51.9 & 44.6
  & - & - & -\\

  PMATrack~\cite{pmatrack}
  & CVPR 2026
  & \underline{64.4} & \underline{58.7} & \underline{50.6}
    & - & - & -
  & \underline{62.7} & \underline{55.9} & \underline{45.8}\\

  \midrule

  \textbf{AINet + CGA (Ours)}
  & -
  & \textbf{65.1} & \textbf{59.4} & \textbf{51.2}
    & \textbf{59.4} & \textbf{54.1} & \textbf{46.6}
  & \textbf{63.5} & \textbf{56.5} & \textbf{46.5}\\

  \bottomrule
\end{tabular}
\caption{Comparison with state-of-the-art methods on LasHeR-Unaligned, LUART, and MUART244. The best and second-best results are highlighted in \textbf{bold} and
\underline{underlined}, respectively.}
\label{tab:sota}
\end{table*}

\section{Experiments}

\subsection{Experimental Settings}

\noindent\textbf{Datasets and Metrics.}
We evaluate CGA on three unaligned RGB-T tracking benchmarks: LasHeR-Unaligned \cite{lasher}, LUART \cite{sfcatrack}, and MUART244 \cite{pmatrack}. LasHeR-Unaligned provides a large-scale and diverse evaluation setting, while LUART focuses on UAV scenarios with varying cross-modal displacement. MUART244 further extends the evaluation to heterogeneous ground and aerial platforms, involving broader sensor configurations and spatial discrepancy patterns. Following the standard evaluation protocol, we report Precision Rate (PR), Normalized Precision Rate (NPR), and Success Rate (SR). PR and NPR measure localization precision in absolute and scale-normalized coordinates, respectively, while SR is computed as the area under the intersection-over-union success curve.

\noindent\textbf{Implementation Details.} All models are implemented in PyTorch and trained on 4 NVIDIA RTX 3090 Ti GPUs. In the first stage, CGA is trained for 20 epochs using AdamW \cite{loshchilov2019decoupled} with a total batch size of 64, an initial learning rate of \(2\times10^{-4}\), and a weight decay of \(1\times10^{-4}\). In the second stage, the downstream trackers are initialized with DropMAE-pretrained backbone weights \cite{wu2023dropmae} and trained following their original configurations. Following existing non-aligned RGB-T protocols, models evaluated on LUART are trained on its official training split, while those evaluated on LasHeR-Unaligned and MUART244 are trained on the LasHeR-Unaligned training set.

\subsection{Comparison with State-of-the-Art Methods}

We equip the strong general RGB-T baseline AINet \cite{lu2025ainet} with CGA (AINet+CGA) and compare it with general trackers (retrained via official implementations on unaligned datasets) and unaligned-specific trackers in Table~\ref{tab:sota}.

\noindent\textbf{Results on LasHeR-Unaligned.} As shown in Table~\ref{tab:sota}, AINet+CGA achieves state-of-the-art performance on LasHeR-Unaligned across all metrics. Compared with the original AINet, incorporating CGA improves PR by 2.4\%. These indicate that even a strong general RGB-T tracker remains sensitive to spatially inconsistent inputs, and that the pseudo-TIR representation generated by CGA provides a more reliable basis for subsequent multimodal interaction.

\noindent\textbf{Results on LUART.} The advantage of CGA becomes more evident on LUART, where UAV motion and viewpoint changes introduce severe and dynamically varying cross-modal misalignment. The sustained gains under these challenging conditions demonstrate the robustness of CGA.

\noindent\textbf{Results on MUART244.} AINet+CGA also maintains a clear performance advantage on MUART244. Its mixed ground-and-aerial acquisition settings introduce more spatial discrepancy patterns. The consistent gains under these heterogeneous conditions further demonstrate the adaptability of CGA to different non-aligned scenarios.

Overall, AINet+CGA improves the downstream tracker and compares favorably with existing alignment-specific methods across all benchmarks. These results support the effectiveness of addressing cross-modal spatial misalignment through conditional feature generation.

\begin{table}[t]
\centering
\small
\setlength{\tabcolsep}{4.6pt}
\begin{tabular}{@{}lccccccc@{}}
\toprule
\multirow[c]{2}{*}{Method}
& \multicolumn{3}{c}{MUART244}
& \multicolumn{3}{c}{LUART}
& \multirow[c]{2}{*}{FPS$\uparrow$} \\
\cmidrule(lr){2-4}
\cmidrule(lr){5-7}
& PR & NPR & SR
& PR & NPR & SR
& \\
\midrule

TBSI
 & 56.0 & 49.3 & 40.1
& 57.2 & 52.2 & 45.1
& 44.1 \\

TBSI + CGA
& 62.2 & 55.0 & 45.2
& 59.2 & 53.6 & 46.5
& 35.7 \\

\midrule

BAT
& 50.7 & 42.9 & 35.8
& 55.8 & 51.2 & 44.0
& 50.5 \\

BAT + CGA
& 60.4 & 53.1 & 43.1
& 58.7 & 53.6 & 46.2
& 42.1 \\

\midrule

AINet
& 57.4 & 50.6 & 40.6
& 56.7 & 51.7 & 44.8
& 38.6 \\

AINet + CGA
& \textbf{63.5} & \textbf{56.5} & \textbf{46.5}
& \textbf{59.4} & \textbf{54.1} & \textbf{46.6}
& 30.7 \\

\bottomrule
\end{tabular}
\caption{Compatibility and efficiency evaluation of CGA with different
RGB-T trackers on MUART244 and LUART.}
\label{tab:compatibility}
\end{table}

\subsection{Compatibility with Diverse RGB-T Trackers}

To assess whether the effectiveness of CGA depends on a particular downstream tracker, we integrate it with three representative RGB-T trackers: TBSI \cite{tbsi}, BAT \cite{cao2024bat}, and AINet \cite{lu2025ainet}. They represent three distinct multimodal interaction paradigms: attention-based interaction, element-wise additive fusion, and Mamba-based interaction, respectively. As shown in Table~\ref{tab:compatibility}, integrating CGA consistently improves TBSI, BAT, and AINet on both MUART244 and LUART, producing clear gains across the evaluated metrics. Among the three trackers, BAT achieves the largest overall improvement. This observation can be attributed to its element-wise additive fusion strategy, which is more sensitive to cross-modal spatial inconsistency and therefore benefits more from the aligned representation generated by CGA.
We further assess the computational overhead of CGA by measuring inference speed before and after integration on a single NVIDIA RTX 3090 Ti GPU. Although CGA introduces moderate runtime overhead, all enhanced trackers maintain practical online tracking speeds. Moreover, since the additional cost is primarily concentrated in the stacked MGGBs, adjusting their depth provides a flexible accuracy--efficiency trade-off for resource-constrained deployment.

\subsection{Ablation Studies}

\noindent\textbf{Component Ablation.}
We investigate the contributions of the generative alignment scheme, TCP, and SFA.
As shown in Table~\ref{tab:component_ablation}, introducing the generative alignment scheme clearly improves the baseline, demonstrating the effectiveness of using feature generation to address cross-modal spatial misalignment.
Adding TCP further improves performance by constructing spatial priors to guide the transfer and reorganization of thermal information.
SFA also enhances the generative baseline by correcting structural inconsistencies during feature generation.

\begin{table}[t]
\centering
\small
\setlength{\tabcolsep}{5.0pt}
\begin{tabular}{@{}ccccccccc@{}}
\toprule
\multicolumn{3}{c}{Components}
& \multicolumn{3}{c}{MUART244}
& \multicolumn{3}{c}{LUART} \\
\cmidrule(lr){1-3}
\cmidrule(lr){4-6}
\cmidrule(lr){7-9}
Gen. & TCP & SFA
& PR & NPR & SR
& PR & NPR & SR \\
\midrule

& &
& 57.4 & 50.6 & 40.6
& 56.7 & 51.7 & 44.8\\

$\checkmark$ & &
& 61.2 & 54.3 & 44.0
& 58.0 & 52.9 & 45.6  \\

$\checkmark$ & $\checkmark$ &
& 62.5 & 55.7 & 45.2
& 58.6 & 53.5 & 46.0\\

$\checkmark$ & & $\checkmark$
& 62.2 & 55.3 & 44.9
& 58.8 & 53.6 & 46.2\\

$\checkmark$ & $\checkmark$ & $\checkmark$
& \textbf{63.5} & \textbf{56.5} & \textbf{46.5}
& \textbf{59.4} & \textbf{54.1} & \textbf{46.6} \\

\bottomrule
\end{tabular}
\caption{Component ablation of the generative alignment scheme
(Gen.), TCP, and SFA on MUART244 and LUART.}
\label{tab:component_ablation}
\end{table}

\noindent\textbf{SFA Scanning Strategies.}
We further study the scanning forms used in SFA. As shown in Table~\ref{tab:sfa_scanning}, both forms improve the baseline without structural scanning. Joint spatial scanning mainly benefits global structural consistency, whereas interleaved pairwise scanning provides more precise local discrepancy modeling. Combining the two strategies achieves the best performance on both benchmarks.

\begin{table}[t]
\centering
\setlength{\tabcolsep}{4.6pt}
\begin{tabular}{@{}cc ccc ccc@{}}
\toprule
\multicolumn{2}{c}{Scanning Forms}
& \multicolumn{3}{c}{MUART244}
& \multicolumn{3}{c}{LUART} \\
\cmidrule(lr){1-2}
\cmidrule(lr){3-5}
\cmidrule(lr){6-8}
Joint & Pairwise
& PR & NPR & SR
& PR & NPR & SR \\
\midrule
         &          & 62.5 & 55.7 & 45.2& 58.6 & 53.5 & 46.0 \\
$\checkmark$ &      & 63.1 & 56.3 & 45.7& 58.9 & 53.8 & 46.3\\
         & $\checkmark$& 62.9 & 56.1 & 45.6& 59.1 & 53.9 & 46.4  \\
$\checkmark$ & $\checkmark$
& \textbf{63.5} & \textbf{56.5} & \textbf{46.5}
& \textbf{59.4} & \textbf{54.1} & \textbf{46.6} \\
\bottomrule
\end{tabular}
\caption{Ablation of the scanning forms in SFA.}
\label{tab:sfa_scanning}
\end{table}

\begin{figure}[t]
\centering
\includegraphics[width=\columnwidth]
{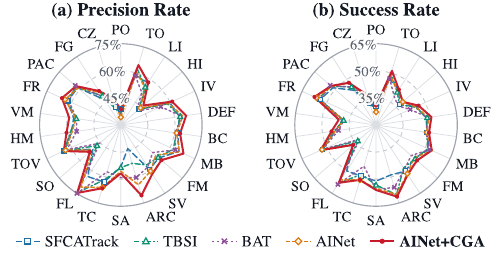}
\caption{Attribute-wise comparison on the LUART test set.}
\label{fig:attribute}
\end{figure}

\begin{figure}[t]
\centering
\includegraphics[width=0.94\columnwidth]
{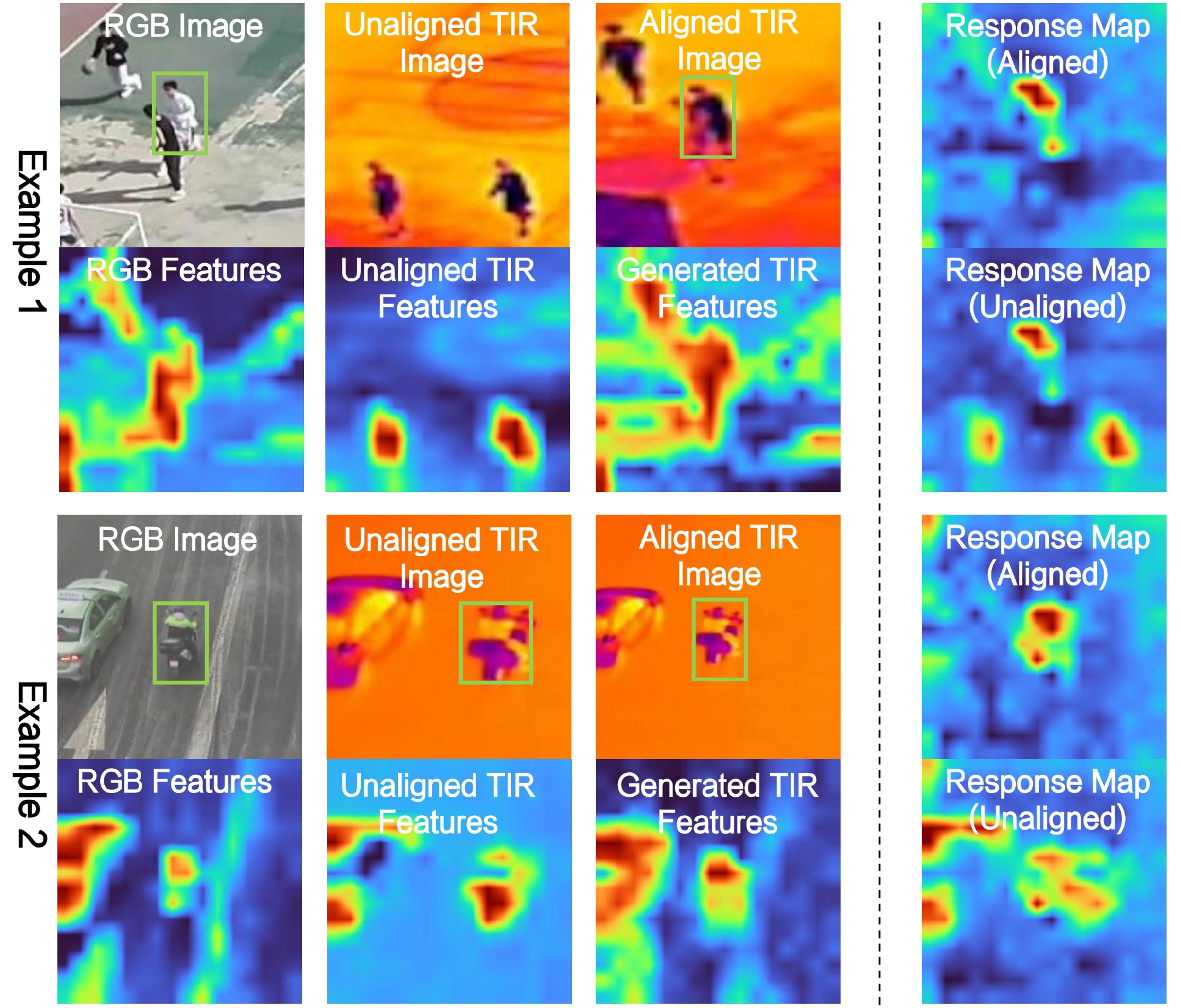}
\caption{Qualitative evaluation of CGA-generated features. ``Aligned'' and ``Unaligned'' maps fuse RGB with CGA-generated and raw unaligned TIR features.}
\label{fig:visualization}
\end{figure}

\subsection{Further Analysis}

\noindent\textbf{Challenge-based Analysis.} As shown in Fig.~\ref{fig:attribute}, AINet + CGA achieves the best performance on most evaluated attributes. The advantages are particularly evident under HM, VM, and CZ, which involve substantial variations in cross-modal spatial relationships caused by UAV motion and camera zooming. These results demonstrate that CGA consistently improves tracking robustness across diverse challenging conditions, especially under dynamic misalignment.

\noindent\textbf{Feature and Response Visualization.}
To qualitatively examine the effect of CGA, Fig.~\ref{fig:visualization} visualizes the RGB, aligned TIR, and non-aligned TIR images, together with their corresponding features and final fused response maps. The generated TIR feature exhibits a spatial organization closer to the aligned TIR while retaining discriminative thermal information, yielding fused responses concentrated around the RGB-referenced target with reduced interference from misaligned regions. Even under extreme misalignment with minimal spatial overlap (Example~1), combining RGB structural cues with scene-level thermal context from the TIR input enables CGA to reconstruct plausible aligned thermal features.

\begin{figure}[!htb]
\centering
\includegraphics[width=0.96\columnwidth]{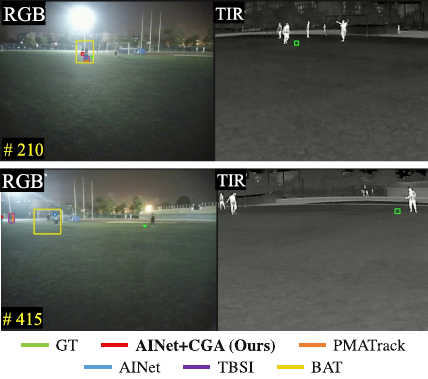}
\caption{Failure case under severe RGB glare and weak TIR.}
\label{fig:failure_case}
\end{figure}

\noindent\textbf{Failure Case Analysis.}
Fig.~\ref{fig:failure_case} shows a representative failure case. When neither RGB nor TIR provides sufficient target cues (e.g., severe RGB glare/blur with weak or ambiguous thermal context), the generated pseudo-TIR feature becomes less discriminative, causing drift toward similar background regions. Thus, CGA relies on at least one modality retaining usable cues, while simultaneous degradation of both is challenging.

\section{Conclusion}

In this work, we proposed Conditional Generative Alignment (CGA) for non-aligned RGB-T tracking. CGA formulates cross-modal alignment as conditional feature generation to reconstruct an RGB-referenced pseudo-TIR representation, using TCP to supply spatial correspondence priors and SFA to correct residual structural inconsistencies during generation. Experiments on LasHeR-Unaligned, MUART244, and LUART show that CGA achieves state-of-the-art performance and consistently improves diverse RGB-T trackers under varied misalignment. In future work, we will explore incorporating temporal context and modality reliability cues to further strengthen robustness when both modalities suffer simultaneous degradation.

\bibliography{reference}

\end{document}